\documentclass{spie}

\usepackage{geometry}
\usepackage{amssymb}
\usepackage{pifont}

\usepackage{booktabs}
\usepackage{siunitx}   
\usepackage{amsmath}

\usepackage{amsmath,amsfonts,amssymb}
\usepackage{subcaption}
\usepackage{caption}
\usepackage{graphicx}
\usepackage{cite}
\usepackage{times}
\usepackage{epsfig}
\usepackage{amsmath}
\usepackage{nccmath}
\usepackage{amssymb}
\usepackage{mwe}
\usepackage{acro}
\usepackage{amssymb}
\usepackage{xcolor,colortbl}
\usepackage{tabularx}
\usepackage{relsize}
\usepackage{pifont}
\usepackage{booktabs}
\usepackage{multirow}
\usepackage{multicol}
\usepackage{adjustbox}
\usepackage{float}
\usepackage{graphicx}
\usepackage{makecell}
\usepackage{tabu}
\usepackage[colorlinks=true, allcolors=blue]{hyperref}
\usepackage[capitalize]{cleveref}
\usepackage{xcolor}

\title{DNA Methylation-Component Regression for Tumor Lineage Classification from H\&E Whole-Slide Images}

\author[a]{Helen Qian}
\author[b]{Nusrat Nizam}
\author[c]{Junchao Zhu}
\author[d]{Zheyu Zhu}
\author[c]{Chongyu Qu}
\author[e]{John Cannon}
\author[f]{Yaohong Wang}
\author[g]{Jiajing Wang}
\author[g]{Cong Shen}
\author[h]{Priya Velu}
\author[g]{Benjamin Liechty}
\author[g]{James Solomon}
\author[b,g]{Mert Sabuncu}
\author[g]{David J. Pisapia}
\author[g]{Ruining Deng}

\affil[a]{Cornell University, Ithaca, NY 14853, USA}
\affil[b]{Cornell Tech, Cornell University, New York, NY 10044, USA}
\affil[c]{Vanderbilt University, Nashville, TN 37235, USA}
\affil[d]{University of Pennsylvania, Philadelphia, PA 19104, USA}
\affil[e]{New York Medical College, Valhalla, NY 10595, USA}
\affil[f]{The University of Texas MD Anderson Cancer Center, Houston, TX 77030, USA}
\affil[g]{Weill Cornell Medicine, New York, NY 10065, USA}
\affil[h]{Stanford University, Palo Alto, CA, 94305, USA}

\begin{document}
\maketitle

\enlargethispage{2\baselineskip}

\begingroup

\setlength{\parindent}{0pt}
\setlength{\hangindent}{0pt}
\setlength{\leftskip}{0pt}
\setlength{\rightskip}{0pt}

\renewcommand{\footnoterule}{%
  \noindent\rule{\textwidth}{0.4pt}\par
}

\footnotetext{%
  \makebox[\textwidth][l]{Further author information: Ruining Deng}\\
  \makebox[\textwidth][l]{\hspace*{1.5em}E-mail: rud4004@med.cornell.edu}%
}
\endgroup

\begin{abstract}
DNA methylation profiling is an established component of integrated diagnosis for diffuse gliomas and other central nervous system tumors. However, its clinical use requires specialized assays and infrastructure, can be costly and time-consuming, and remains unavailable at many hospitals. In this study, we developed a unified framework for classifying a custom five-group methylation-derived tumor-lineage label from hematoxylin and eosin (H\&E) whole-slide images (WSIs). Using matched WSIs and DNA methylation profiles, we compared WSI-only classification, patient-contrastive supervision, lineage-contrastive supervision, methylation-component regression, and combined lineage-contrastive and regression supervision using a shared gated-attention multiple-instance learning backbone and identical case-grouped five-fold cross-validation. Methylation measurements were used only during training, whereas inference required only the WSI. Patient-contrastive loss achieved the highest observed macro-averaged area under the receiver operating characteristic curve of \(0.784\), compared with  {\(0.702\)} for WSI-only classification, with a case-clustered difference of  {\(+0.081\)} and a 95\% confidence interval of \([+0.016,+0.137]\).
\end{abstract}

\keywords{Computational pathology, whole-slide imaging, DNA methylation, multiple-instance learning, methylation-component regression, tumor lineage classification}

\section{Description of purpose}
\label{sec:intro}

\begin{figure}[htbp]
\centering
\includegraphics[
width=\textwidth,
keepaspectratio,
]{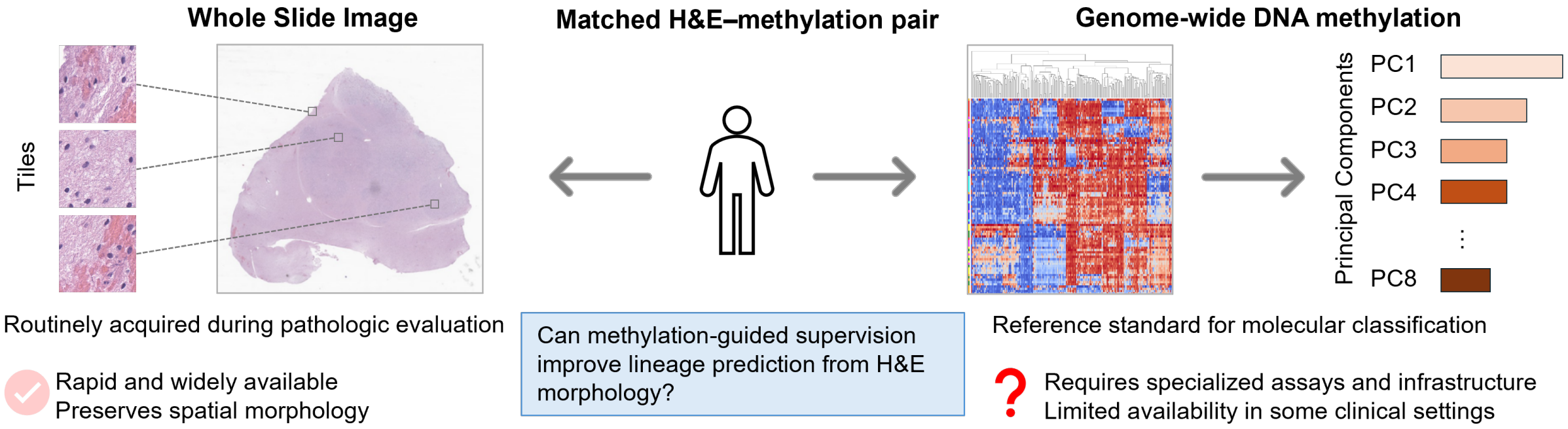}
\caption{
\textbf{Study motivation and multimodal data structure.}
Routine H\&E WSIs provide spatially resolved tumor morphology, whereas matched genome-wide DNA methylation profiles are summarized as low-dimensional principal components for training-time supervision. We investigate whether methylation-guided supervision improves WSI-based classification of a custom five-group methylation-derived tumor-lineage label. DNA methylation measurements are available during training only, and inference requires only the WSI.
}
\label{fig:motivation}
\end{figure}

DNA methylation profiling provides information about tumor cell lineage, developmental state, and molecular subtype. These molecular distinctions can influence diagnostic interpretation and subsequent treatment~\cite{ancajas2023cellularc,delpu2013dna,jones2002dna}. In central nervous system (CNS) tumors, methylation-based classification has become an established diagnostic adjunct within integrated histomolecular diagnosis and can help refine diagnostically ambiguous cases~\cite{capper2018dna,hoang_prediction_2024,wu2022impact}. Despite its clinical value, genome-wide methylation profiling requires dedicated molecular assays and specialized laboratory infrastructure, may involve substantial cost and turnaround time, and remains unavailable at many hospitals~\cite{heyn2012dna,rendek2024current,li2025advance} (Fig.~\ref{fig:motivation}). By contrast, hematoxylin and eosin (H\&E) stained tissue sections are routinely generated during standard pathologic evaluation. Whole-slide images (WSIs) derived from these sections provide a more widely available source of information from which molecularly relevant tumor features might be recovered.~\cite{baxi2022digital,hijazi2024digital}

Prior computational pathology studies have demonstrated that tumor morphology can support WSI-level diagnosis and representation learning, with multiple-instance learning utilized as a common strategy for aggregating local histologic features into slide-level representations~\cite{deng2024cross,reisenbuchler2025top}. Deep learning models have predicted somatic mutations, microsatellite instability, transcriptomic programs, spatial gene expression, and other molecular phenotypes from histopathology~\cite{coudray_classification_2018,fu_pan-cancer_2020,zhu2025img2st,zhu2025magnet,ancajas2023harnessing}. Related studies have integrated histology with genomic, transcriptomic, demographic, or textual information through feature fusion, shared representations, molecular-informed supervision, and cross-modal attention~\cite{cui2022survival,deng2024cross,deng2023democratizing,zhu2025asign}. However, comparatively fewer studies have examined the relationship between histomorphology and the epigenome~\cite{kather_pan-cancer_2020,hoang_prediction_2024}, particularly for CNS tumors~\cite{capper2018dna,frank_diagnostic_2022}. Therefore, it remains unclear how methylation information should best be incorporated into WSI model training and whether useful cross-modal correspondence primarily reflects patient-specific molecular variation or lineage-level molecular structure.

To address these questions, we developed a unified framework for classifying a five-group methylation-derived tumor lineage label from H\&E WSIs. Using matched WSIs and DNA methylation profiles from a heterogeneous cohort of CNS and related tumors, we implemented five training configurations on a shared gated-attention multiple-instance learning backbone and multilayer perceptron classifier under identical case-grouped five-fold cross-validation: WSI-only, patient-contrastive, lineage-contrastive, methylation-component regression, and lineage-contrastive + regression. For the methylation-supervised configurations, methylation measurements were used only during training; lineage prediction at inference required only the WSI.  {Patient-contrastive supervision, which aligns each slide representation with its matched methylation profile during training, achieved the highest observed performance, and methylation-component regression also exceeded WSI-only classification, suggesting that training-time methylation supervision can improve WSI-based tumor lineage classification.}

\section{Methods}
\label{sec:methods}

\begin{figure}[htbp]
\centering
\includegraphics[
width=\textwidth,
keepaspectratio
]{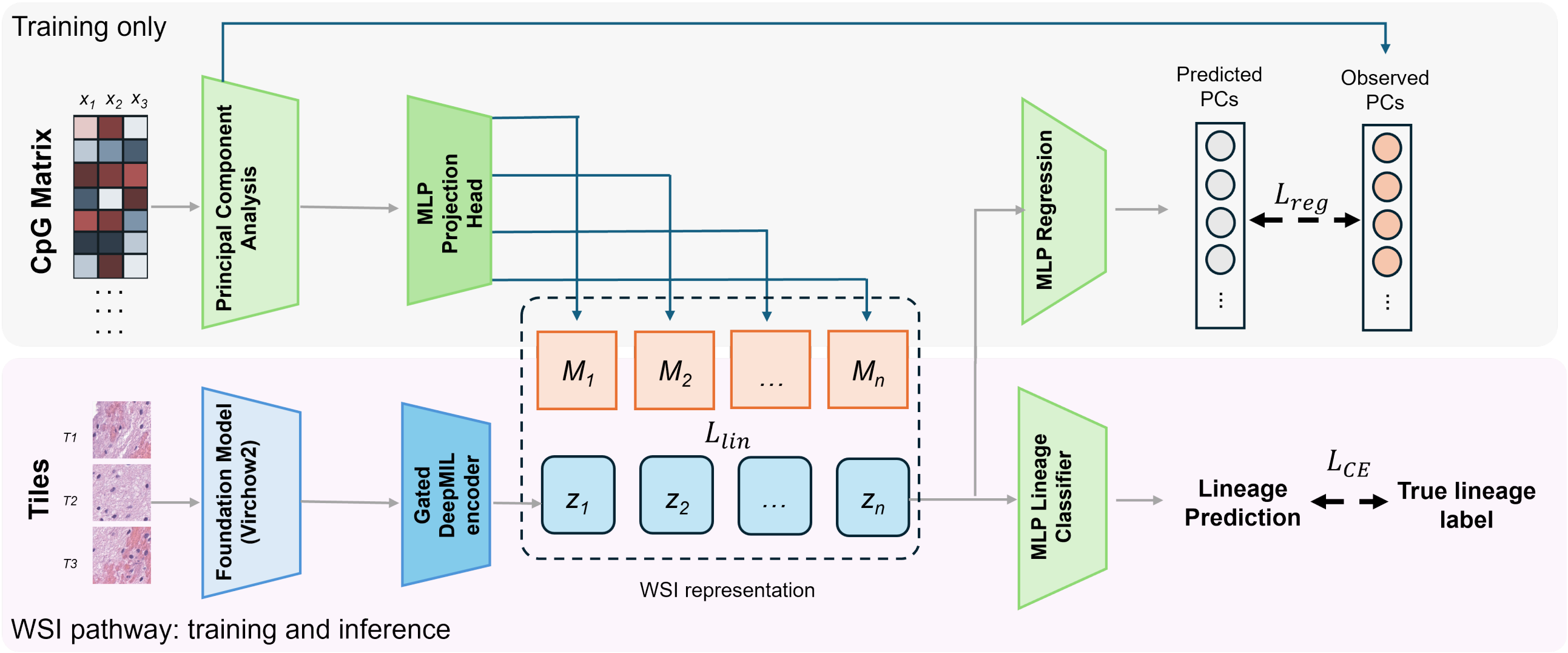}
\caption{
\textbf{Lineage-contrastive + regression training configuration.}
The training-only methylation pathway uses fold-specific principal component analysis and an MLP projection head to produce projected methylation representations \(M_i\). A frozen Virchow2 encoder and gated-attention DeepMIL encoder produce WSI representations \(z_i\). The loss \(\mathcal{L}_{\mathrm{lin}}\) aligns the two representations, while the regression and classification heads operate directly on \(z_i\) using \(\mathcal{L}_{\mathrm{reg}}\) and \(\mathcal{L}_{\mathrm{CE}}\), respectively. Inference retains only the WSI pathway and lineage classifier.
}
\label{fig:overview}
\end{figure}

We evaluated five training configurations that used the same WSI-encoder and lineage-classification architectures, but differed in their auxiliary training objectives: WSI-only, patient-contrastive, lineage-contrastive, methylation-component regression, and lineage-contrastive + regression. The WSI-only configuration served as the baseline, whereas the other four configurations incorporated methylation-derived supervision during training. Methylation measurements were not required at inference; all configurations predicted tumor lineage directly from the WSI. The complete framework is illustrated in Fig.~\ref{fig:overview}.

\subsection{Shared WSI encoder}
\label{sec:m_encoder}

Each slide \(i\) is represented as a variable-size bag of pretrained tile embeddings, as described in Section~\ref{sec:data}. Let \(\mathbf{x}_{ij} \in \mathbb{R}^{d_{\mathrm{tile}}}\) denote the pretrained embedding of tile \(j\) from slide \(i\), where \(d_{\mathrm{tile}}=2560\) for the primary experiments and is adjusted to match the output dimension of each foundation model in the encoder ablation. A gated-attention multiple-instance learning (MIL) encoder, DeepMIL~\cite{ilse_attention-based_2018-1}, aggregates the tile embeddings into a \(256\)-dimensional slide representation. Each tile embedding is passed independently through a two-layer multilayer perceptron (MLP), \(d_{\mathrm{tile}} \rightarrow 512 \rightarrow 256\), with rectified linear unit (ReLU) activations and dropout of \(0.25\) after each layer, producing \(\mathbf{h}_{ij} \in \mathbb{R}^{256}\). The gated-attention mechanism assigns a normalized weight to each tile and aggregates the tile representations as

\begin{equation}
e_{ij}
=
\mathbf{w}^{\top}
\left[
\tanh\left(\mathbf{V}\mathbf{h}_{ij}\right)
\odot
\sigma\left(\mathbf{U}\mathbf{h}_{ij}\right)
\right],
\qquad
a_{ij}
=
\frac{\exp(e_{ij})}
{\sum_{r=1}^{n_i}\exp(e_{ir})},
\qquad
\mathbf{z}^{\mathrm{WSI}}_i
=
\sum_{j=1}^{n_i}a_{ij}\mathbf{h}_{ij},
\label{eq:mil}
\end{equation}
where \(n_i\) is the number of sampled tiles from slide \(i\). In Eq.~\ref{eq:mil}, \(\mathbf{V},\mathbf{U}\in\mathbb{R}^{128\times256}\) parameterize the two attention branches, and \(\mathbf{w}\in\mathbb{R}^{128}\) maps their element-wise combination to the scalar attention logit \(e_{ij}\). The functions \(\tanh(\cdot)\) and \(\sigma(\cdot)\) denote the hyperbolic tangent and sigmoid functions, respectively, and \(\odot\) denotes element-wise multiplication. The resulting coefficients satisfy \(\sum_{j=1}^{n_i}a_{ij}=1\), and their weighted sum produces the slide representation \(\mathbf{z}^{\mathrm{WSI}}_i\in\mathbb{R}^{256}\). All five training configurations use the same WSI-encoder architecture and definition of \(\mathbf{z}^{\mathrm{WSI}}_i\), although each configuration is trained separately.

\subsection{Tumor lineage classification}
\label{sec:m_cls}

For each record \(i\), tumor lineage is predicted directly from the slide representation \(\mathbf{z}^{\mathrm{WSI}}_i\) using a two-layer MLP classification head with dimensions \(256 \rightarrow 64 \rightarrow C\), a ReLU activation, and dropout of \num{0.30}. The output layer produces logits \(\boldsymbol{\ell}_i\in\mathbb{R}^{C}\), and the corresponding class probabilities are \(p_{ic}=\operatorname{softmax}(\boldsymbol{\ell}_i)_c\), where  {\(C=\num{5}\)}. All five training configurations use the class-weighted cross-entropy loss

\begin{equation}
\mathcal{L}_{\mathrm{CE}}
=
-\frac{1}{N}
\sum_{i=1}^{N}
w_{y_i}\log p_{i,y_i},
\qquad
w_c
=
\frac{N_{\mathrm{tr}}}{C_{\mathrm{present}}n_c},
\label{eq:ce}
\end{equation}
where \(N\) is the number of records in the batch, \(N_{\mathrm{tr}}\) is the number of records in the training partition, \(n_c\) is the number of training records assigned to class \(c\), and \(C_{\mathrm{present}}\) is the number of classes represented in that partition. The weights are calculated separately using only the training partition of each fold. The loss in Eq.~\ref{eq:ce} is the only objective shared by all five training configurations.

\subsection{Methylation-component construction}
\label{sec:m_meth}

After selecting the \num{46739} most variable methylation probes across the full cohort, as described in Section~\ref{sec:data}, we used principal component analysis (PCA) to construct the methylation targets. Within each cross-validation fold, PCA was fitted using only the training partition and applied unchanged to the corresponding validation and test partitions. The probe values were centered but not scaled to unit variance before PCA. The resulting component scores were standardized using means and standard deviations estimated from the training partition and applied unchanged to the validation and test partitions. The primary experiments used \(K=\num{8}\) components, producing an observed methylation-component vector \(\mathbf{m}_i\in\mathbb{R}^{K}\) for each matched WSI-array record \(i\). These fold-specific vectors were used as targets for contrastive and regression supervision.

\subsection{Methylation-guided contrastive supervision}
\label{sec:m_contrastive}

A two-layer MLP projection head \(g\), with dimensions \(K \rightarrow 128 \rightarrow 256\) and a ReLU activation, maps the observed methylation-component vector into the WSI representation space:

\[
\mathbf{z}^{\mathrm{meth}}_i
=
g\left(\mathbf{m}_i\right).
\]

Only the methylation branch contains a projection head; the WSI representation \(\mathbf{z}^{\mathrm{WSI}}_i\) enters the contrastive objectives directly. Within each contrastive objective, both representations are \(\ell_2\)-normalized, and \(\operatorname{sim}(\cdot,\cdot)\) denotes their cosine similarity. The temperature is fixed at \(\tau=\num{0.1}\). Each objective is calculated in both the WSI-to-methylation and methylation-to-WSI directions, and the two directional losses are averaged.

The patient-contrastive objective uses cross-modal InfoNCE~\cite{rusak_infonce_2025}. For each anchor, its matched cross-modal record is the positive target, and all unmatched records in the batch are included as negatives:

\begin{equation}
\mathcal{L}_{\mathrm{inst}}
=
-\frac{1}{2N}
\sum_{(\mathbf{a},\mathbf{b})\in\mathcal{D}}
\sum_{i=1}^{N}
\log
\frac{
\exp\left(\operatorname{sim}(\mathbf{a}_i,\mathbf{b}_i)/\tau\right)
}{
\sum_{q=1}^{N}
\exp\left(\operatorname{sim}(\mathbf{a}_i,\mathbf{b}_q)/\tau\right)
},
\qquad
\mathcal{D}
=
\left\{
(\mathbf{z}^{\mathrm{WSI}},\mathbf{z}^{\mathrm{meth}}),
(\mathbf{z}^{\mathrm{meth}},\mathbf{z}^{\mathrm{WSI}})
\right\}.
\label{eq:infonce}
\end{equation}

No same-case mask was applied to remove sibling records from the negative denominator in Eq.~\ref{eq:infonce}. Consequently, when a case contributed two slides, its two records were treated as negatives for one another. Because training is full-batch, such sibling records are always present together.  {Note that in the analyzed cohort of \num{80} records, \num{2} of the \num{78} cases contributed two slides each.}  {Across the five training partitions of this cohort, between \num{0} and \num{4} of \num{50}--\num{53} training records were affected.}

The lineage-contrastive objective uses supervised contrastive learning~\cite{khosla_supervised_2021}. For record \(i\), the positive set is

\[
P(i)
=
\left\{
p\in\{1,\ldots,N\}:y_p=y_i
\right\},
\]

which contains the matched cross-modal record and all other records with the same tumor-lineage label. The symmetric lineage-contrastive loss is

\begin{equation}
\mathcal{L}_{\mathrm{lin}}
=
-\frac{1}{2N}
\sum_{(\mathbf{a},\mathbf{b})\in\mathcal{D}}
\sum_{i=1}^{N}
\frac{1}{|P(i)|}
\sum_{p\in P(i)}
\log
\frac{
\exp\left(\operatorname{sim}(\mathbf{a}_i,\mathbf{b}_p)/\tau\right)
}{
\sum_{q=1}^{N}
\exp\left(\operatorname{sim}(\mathbf{a}_i,\mathbf{b}_q)/\tau\right)
}.
\label{eq:supcon}
\end{equation}

In Eq.~\ref{eq:supcon}, records with different lineage labels serve as negatives, whereas sibling records from the same case are included as positives because each case has a single tumor-lineage label. Both contrastive objectives use only cross-modal similarities; no WSI-to-WSI or methylation-to-methylation similarities are included.

\subsection{Methylation-Component Regression Supervision}
\label{sec:m_reg}

A two-layer MLP regression head \(r\), with dimensions \(256 \rightarrow 64 \rightarrow K\) and a ReLU activation, predicts the observed methylation-component vector directly from the shared WSI representation, such that \(\widehat{\mathbf{m}}_i=r(\mathbf{z}^{\mathrm{WSI}}_i)\). The regression objective is the mean squared error between the predicted and observed components:

\begin{equation}
\mathcal{L}_{\mathrm{reg}}
=
\frac{1}{NK}
\sum_{i=1}^{N}
\left\lVert
\widehat{\mathbf{m}}_i-\mathbf{m}_i
\right\rVert_2^2.
\label{eq:reg}
\end{equation}

The loss in Eq.~\ref{eq:reg} provides continuous methylation-component supervision to the regression head and shared WSI encoder.

\subsection{Training Configurations and Objectives}
\label{sec:m_configs}

Within each training run, every enabled loss was normalized by its value at the first optimization step, such that \(\widetilde{\mathcal{L}}_q=\mathcal{L}_q/\mathcal{L}^{(0)}_q\), where \(\mathcal{L}^{(0)}_q\) is the initial value of loss \(q\). The total training objective was

\begin{equation}
\mathcal{L}
=
w_{\mathrm{CE}}\widetilde{\mathcal{L}}_{\mathrm{CE}}
+
w_{\mathrm{inst}}\widetilde{\mathcal{L}}_{\mathrm{inst}}
+
w_{\mathrm{lin}}\widetilde{\mathcal{L}}_{\mathrm{lin}}
+
w_{\mathrm{reg}}\widetilde{\mathcal{L}}_{\mathrm{reg}}.
\label{eq:objective}
\end{equation}

All configurations used \(w_{\mathrm{CE}}=1\), with the remaining weights specified in Table~\ref{tab:configs}. The methylation projection head and regression head are separate auxiliary branches, and neither output is provided to the lineage-classification head. Each enabled auxiliary loss backpropagates through the shared WSI encoder.

\begin{table}
  \centering
  \caption{Loss weights for the five training configurations in Eq.~\ref{eq:objective}. All configurations use \(w_{\mathrm{CE}}=1\); blank entries indicate weights of zero.}
  \label{tab:configs}
  \begin{tabular}{lccc}
    \toprule
    \textbf{Training configuration}
    & \(w_{\mathrm{inst}}\)
    & \(w_{\mathrm{lin}}\)
    & \(w_{\mathrm{reg}}\) \\
    \midrule
    WSI-only
    & & & \\
    Patient-contrastive
    & 0.5 & & \\
    Lineage-contrastive
    & & 0.5 & \\
    Methylation-component regression
    & & & 1.0 \\
    Lineage-contrastive + regression 
    & & 0.5 & 1.0 \\
    \bottomrule
  \end{tabular}
\end{table}

\subsection{Inference}
\label{sec:m_inference}

At inference, only the WSI encoder and lineage-classification head are retained. The methylation projection head \(g\) and regression head \(r\), when present, are discarded, and tumor lineage is predicted directly from \(\mathbf{z}^{\mathrm{WSI}}_i\). Thus, all five training configurations require only the WSI at inference and do not require measured DNA methylation.





\section{Data \& Experiments}
\label{sec:data_experiments}

\subsection{Dataset}
\label{sec:data}

 {We assembled a paired cohort containing \num{80} diagnostic WSIs from \num{78} cases.} Each case corresponded to one patient; we therefore use \emph{case} throughout the manuscript. Each case was associated with exactly one genome-wide DNA methylation array, and  {two} cases contributed two diagnostic WSIs each, so pairing every WSI with its case-matched array produced  {\num{80}} WSI-methylation records. Each pairing was treated as a separate modeling record, and because a case carries a single array, the two records of a two-slide case share the same methylation profile and differ only in their WSI. All records belonging to a case were assigned to the same cross-validation fold. The cohort composition and detailed record counts are summarized in Table~\ref{tab:cohort}.

\noindent\textbf{WSIs.}
Diagnostic H\&E-stained slides were digitized using four Aperio ScanScope scanners at \(40\times\) objective magnification and a resolution of \num{0.262}--\num{0.263}\,\si{\micro\meter} per pixel. Each slide was divided into nonoverlapping \(\num{256}\times\num{256}\)-pixel tiles at full resolution, corresponding to a field of view of approximately \num{67}\,\si{\micro\meter}. Tiles were retained when more than \num{8}\% of their pixels were classified as tissue, fewer than \num{3}\% as pen ink, fewer than \num{30}\% as neutral gray haze, and their grayscale standard deviation exceeded \num{12}. This procedure produced approximately \num{2400}--\num{64000} retained tiles per slide before the subsampling described in Section~\ref{sec:experiments}. For the primary experiments, each retained tile was encoded independently using Virchow2~\cite{zimmermann_virchow2_2024}, producing a \num{2560}-dimensional tile embedding.

\noindent\textbf{DNA methylation profiles.}
Genome-wide DNA methylation profiles were measured using Illumina Infinium MethylationEPIC v2.0 arrays. Raw \texttt{.idat} files were processed using the openSesame pipeline~\cite{zhou2018sesame}, which generated beta values and detection \(p\)-values using P-value with out-of-band array hybridization (pOOBAH). Probes detected at \(p<\num{0.01}\) in at least \num{90}\% of samples were retained, leaving \num{662406} probes. Restriction to cytosine-phosphate-guanine (CpG) probes and removal of the EPIC v2.0 replicate-probe suffixes left \num{660302} probes. Beta values were transformed to M-values using \(M=\log_2\!\left[\beta/(1-\beta)\right]\). Before cross-validation, the \num{50000} CpGs with the highest variance across the full cohort were selected. De-duplication left \num{49141} unique probes, and removing probes with any missing values produced the final set of \num{46739} probes used in all experiments.

\noindent\textbf{Lineage labels.}
\label{sec:labels}
 {The final tumor-lineage labels follow the per-case DJP\_RECC lineage assignments provided by clinicians at Weill Cornell, which group cases into five lineage classes. These assignments are made by diagnosis rather than by Superfamily alone, so two methylation-based \emph{Superfamily} assignments were split across classes: low-grade glial/glioneuronal/neuroepithelial tumours were assigned to Glial or to Neuronal / neuroblastic / glioneuronal, and tumours of the sellar region to Glial or to Epithelial / neuroepithelial interface, according to each case's diagnosis. Table~\ref{tab:cohort} lists the Superfamily assignments that fall into each class.} The same class names and order are used throughout the text, tables, and figures.

\subsection{Experimental settings}
\label{sec:experiments}

The five training configurations defined in Table~\ref{tab:configs} were evaluated using identical tile sampling, data partitions, and optimization settings.

\noindent\textbf{Tile sampling.}
For each slide, a fixed pool of at most \num{2048} retained tiles was selected once using a deterministic slide-specific seed. During training, one bag of \num{256} tiles was sampled from this pool at each epoch. During validation and testing, \num{8} fixed bags of \num{256} tiles were generated once for each slide and reused across configurations, initialization seeds, and epochs. The resulting \num{8} slide representations were averaged before classification. If a slide contained no more than \num{256} retained tiles, its complete tile pool was used as a single bag during both training and evaluation.

\noindent\textbf{Optimization.}
 {All configurations were trained using Adam optimization with a learning rate of \(3\times10^{-3}\) and a weight decay of \(10^{-4}\).} Each epoch consisted of one full-batch update over all training records in the corresponding fold. Training continued for at most \num{100} epochs, with linear learning-rate warmup during the first \num{10} epochs followed by cosine decay to zero. Gradient clipping was not applied.

Model selection used the validation macro-AUROC of the lineage-classification head. The checkpoint with the highest validation score was retained, with a minimum improvement of \(10^{-4}\). Training stopped after \num{20} consecutive epochs without improvement, and early stopping was disabled during warmup. Methylation-dependent losses were calculated only on the training partition; the validation partition was used only for model selection. Each configuration was trained using five initialization seeds, numbered \num{0}--\num{4}.

\noindent\textbf{Cross-validation.}
All configurations used case-grouped, lineage-stratified five-fold cross-validation implemented using \texttt{StratifiedGroupKFold}. Records from the same case were assigned to the same fold, and the outer-fold seed was fixed at \num{42}. Within each outer fold, a validation partition was selected from the remaining four folds using a second case-grouped, lineage-stratified five-fold split with seed \num{43}; the first resulting split was used. Except for the full-cohort variance filtering described in Section~\ref{sec:data}, PCA, component-score standardization, and class-weight estimation were fitted using only the training partition and applied unchanged to the validation and test partitions. The same outer folds were used for all training configurations and ablation studies.

\noindent\textbf{Reference settings.}
Primary analyses used Virchow2 with \(K=\num{8}\) methylation components. These settings were selected after inspecting ablations conducted on the same cross-validation folds rather than being prespecified. Virchow2 produced the highest observed mean macro-AUROC across all five configurations (Table~\ref{tab:ablation_encoder}), while \(K=\num{8}\) was highest for patient contrastive and methylation-component regression; \(K=\num{4}\) was highest for lineage-contrastive and lineage-contrastive + regression arm (Table~\ref{tab:supervision_npcs}). These settings should therefore be interpreted as post hoc reference choices rather than independently validated optima, and the absolute primary results may be optimistic.

\noindent\textbf{Observed methylation-component control.}
A class-balanced multinomial logistic-regression model was fitted to the observed fold-specific methylation components using the same cross-validation partitions. It received no WSI input and served as an observed molecular reference rather than a performance ceiling.

\noindent\textbf{Evaluation.}
The primary metrics were one-vs-rest macro-AUROC and macro-AUPR across the five tumor-lineage classes. For each initialization seed, predictions from the five outer test folds were pooled into  {\num{80}} out-of-fold (OOF) predictions, one per WSI--methylation record. All records from the same case were held out together. Neural-model and per-lineage results are reported as the mean \(\pm\) standard deviation (SD) across five initialization seeds. Because the observed methylation-component control has no random initialization, its results are reported as the mean \(\pm\) SD across the five folds.  {Meningeal / mesenchymal / mesoderm had no held-out records in one fold; that class was excluded from that fold's macro-average rather than imputed, so one fold was averaged over four classes and the other four folds over all five. When the control predictions were instead pooled across folds, as for the WSI-based configurations, the macro-AUROC and macro-AUPR were \num{0.918} and \num{0.809}, respectively.}

Paired differences in macro-AUROC and macro-AUPR were evaluated using \num{1000} paired case-clustered bootstrap resamples. Each resample drew the \num{78} cases with replacement while retaining all records belonging to each selected case. Within each replicate, the metric was calculated separately for each configuration and initialization seed, averaged across the five seeds, and then differenced between the paired configurations. The reported \num{95}\% confidence intervals are the \num{2.5}th and \num{97.5}th percentiles of these bootstrap differences. Predictions were not averaged across seeds before metric calculation.

\begin{table}[t]
  \centering
  \caption{ {Tumor-lineage mapping and cohort distribution. Counts are WSI--methylation records and distinct cases. The class order is used throughout the manuscript.}}
  \label{tab:cohort}
  \begin{tabularx}{\textwidth}{@{}p{0.23\textwidth}Xrr@{}}
    \toprule
    \textbf{Tumor-lineage class}
    & \textbf{Included Superfamily assignments}
    & \textbf{Records}
    & \textbf{Cases} \\
    \midrule
    Glial
    & Adult-type diffuse gliomas; Paediatric-type diffuse high-grade gliomas; Ependymal tumours; Circumscribed astrocytic tumours; Low-grade glial/glioneuronal/neuroepithelial tumours; Diffuse glioma, MAPK altered, cell-cycle activated; Tumours of the sellar region
    & \num{41}
    & \num{40} \\

    Neuronal / neuroblastic / glioneuronal
    & Low-grade glial/glioneuronal/neuroepithelial tumours; Pineal parenchymal and retinal tumours; Medulloblastoma; Other CNS embryonal tumours; Central neurocytoma; Esthesioneuroblastoma
    & \num{19}
    & \num{19} \\

    Epithelial / neuroepithelial interface
    & Choroid plexus tumours; Pineal tumours; Tumours of the sellar region; Sinonasal undifferentiated carcinoma, IDH2-mutant
    & \num{8}
    & \num{8} \\

    Meningeal / mesenchymal / mesoderm
    & Meningioma; Mesenchymal, non-meningothelial tumours involving the CNS; Rhabdomyosarcoma
    & \num{6}
    & \num{5} \\

    Neural crest / Peripheral nerve
    & Cranial and paraspinal nerve tumours; Neuroblastoma; Metastases to the CNS
    & \num{6}
    & \num{6} \\
    \midrule
    \multicolumn{2}{l}{\textbf{Total}}
    & \textbf{\num{80}}
    & \textbf{\num{78}} \\
    \bottomrule
  \end{tabularx}
\end{table}

\section{Results}
\label{sec:results}

\subsection{Tumor lineage classification}

\begin{figure}[htbp]
\centering
\includegraphics[trim = 0cm 1cm 0cm 0cm, clip,
width=0.9\textwidth,
keepaspectratio
]{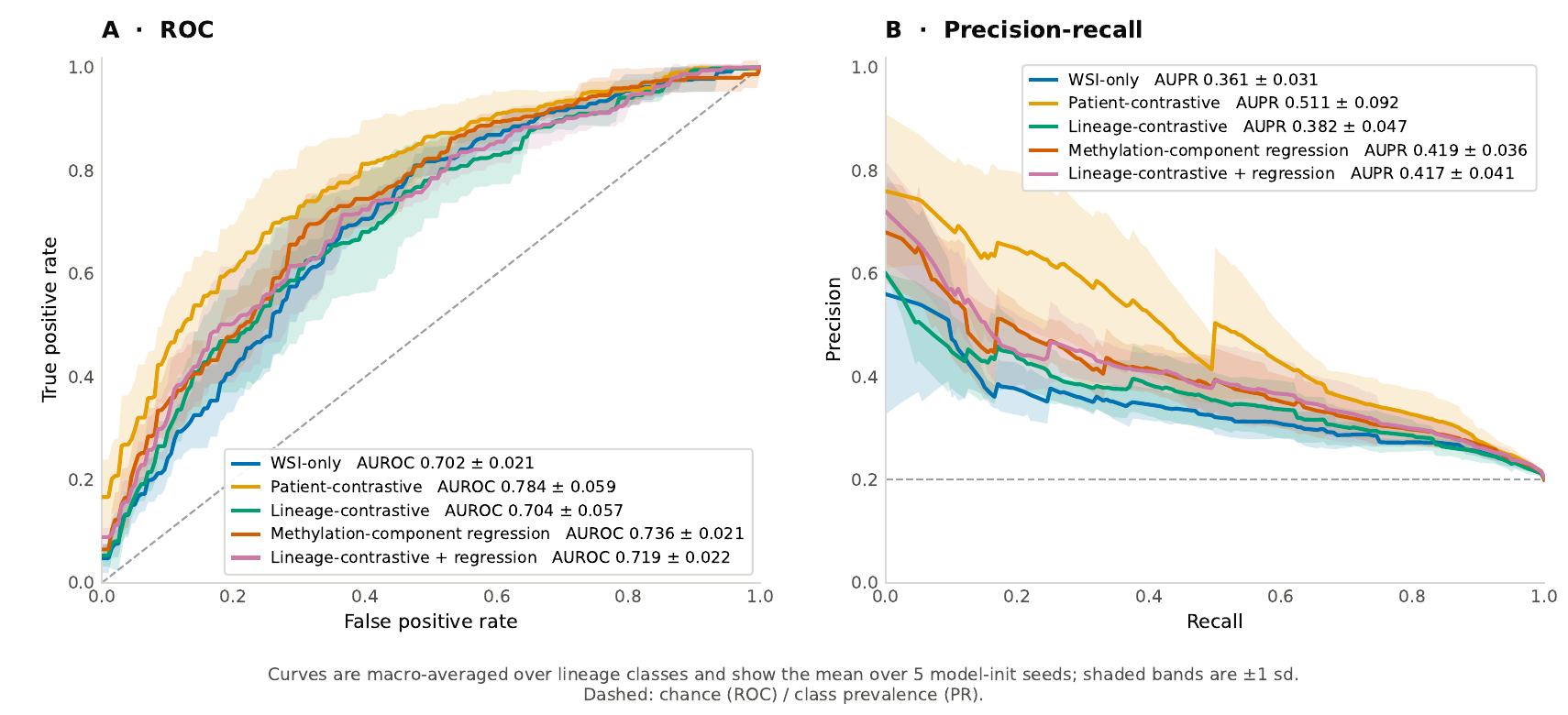}
\caption{
 {Tumor-lineage classification curves for the five training configurations under Virchow2 with \(K=8\). (A) ROC and (B) PR curves were constructed from pooled out-of-fold one-vs-rest predictions for each initialization seed and macro-averaged across the five classes. The curves show the mean across five seeds, and the shaded regions represent \(\pm 1\) standard deviation across seeds. Dashed lines indicate the no-skill ROC reference and the macro-averaged PR reference of approximately \(1/5\).}
}
\label{fig:results}
\end{figure}

 {
Table~\ref{tab:experiments} summarizes the primary classification results for the five training configurations, and Fig.~\ref{fig:results} shows the corresponding receiver operating characteristic (ROC) and precision-recall (PR) curves. The patient-contrastive training configuration achieved the highest observed macro-AUROC of \(0.784\), compared with \(0.702\) for WSI-only classification, and also achieved the highest macro-AUPR of 0.511. It should be noted that case-clustered bootstrap intervals for macro-AUROC excluded zero for \textbf{patient-contrastive supervision} and methylation-component regression relative to WSI-only classification, but not for lineage-contrastive supervision \textbf{or the combined configuration}. }

With the configurations we tested, the patient-contrastive arm and methylation-component regression arm  {achieved significantly higher macro-AUROC than the WSI-only floor (case-clustered 95\% confidence intervals excluding zero; Table~\ref{tab:experiments})}. 

However, pairwise comparisons provided limited evidence about whether lineage-contrastive supervision and methylation-component regression were complementary. The combined configuration improved over lineage-contrastive supervision alone on both metrics. Relative to regression alone, however, performance was not significantly improved or degraded, and relative to WSI-only, performance was also not significantly improved.

To characterize lineage-specific performance under methylation-component regression, Table~\ref{tab:perclass} reports the corresponding one-vs-rest results. The AUROC for neural crest/peripheral nerve tissue was highest (0.817), though with only 6 cases, it is difficult to claim the reliability of this performance. The model performs well on the Glial lineage in both AUROC and AUPR, suggesting that the model would benefit from a higher sample size with the other 4 tumor lineages. Because the no-skill AUPR baseline depends on class prevalence, class-specific AUPR values should be interpreted together with the corresponding sample counts.

\begin{table}
\centering
\caption{
 {Primary tumor-lineage classification results under Virchow2~\cite{zimmermann_virchow2_2024} with \(K=\num{8}\). WSI-based results are reported as mean \(\pm\) SD across five seeds, whereas the deterministic control is reported as mean \(\pm\) SD across five folds. Differences from WSI-only include \num{95}\% confidence intervals from \num{1000} paired case-clustered bootstrap resamples. Bold indicates the highest observed mean among the WSI-based configurations.}
}
  \label{tab:experiments}
  \begin{adjustbox}{max width=\textwidth}
  \begin{tabular}{lccc}
    \toprule
    \textbf{Training configuration}
    & \textbf{Macro-AUROC}
    & \(\boldsymbol{\Delta}\) \textbf{vs. WSI-only (95\% CI)}
    & \textbf{Macro-AUPR} \\
    \midrule
    WSI-only
    & $0.702 \pm 0.021$
    & N/A
    & $0.361 \pm 0.031$ \\

    Patient-contrastive~\cite{rusak_infonce_2025}
    & $\mathbf{0.784 \pm 0.059}$
    & $+0.081\;[+0.016,\,+0.137]$
    & $\mathbf{0.511 \pm 0.092}$ \\

    Lineage-contrastive~\cite{khosla_supervised_2021}
    & $0.704 \pm 0.057$
    & $+0.002\;[-0.052,\,+0.053]$
    & $0.382 \pm 0.047$ \\

    Methylation-component regression
    & $0.736 \pm 0.021$
    & $+0.033\;[+0.011,\,+0.055]$
    & $0.419 \pm 0.036$ \\

    Lineage-contrastive + regression
    & $0.719 \pm 0.022$
    & $+0.017\;[-0.035,\,+0.077]$
    & $0.417 \pm 0.041$ \\

    \midrule
    \multicolumn{4}{l}{\emph{Observed molecular control without WSI input}} \\

    Observed methylation-component control
    & $0.925 \pm 0.046$
    & N/A
    & $0.823 \pm 0.112$ \\
    \bottomrule
  \end{tabular}
  \end{adjustbox}
\end{table}

\begin{table}
  \centering
  \caption{
   {Per-lineage performance of methylation-component regression under Virchow2 with \(K=8\). Metrics were calculated from pooled out-of-fold predictions for each seed and are reported as mean \(\pm\) standard deviation across five seeds. Sample size \(n\) is the number of records.}
  }
  \label{tab:perclass}
  \begin{tabular}{lccc}
    \toprule
    \textbf{Tumor-lineage class}
    & \(\boldsymbol{n}\) \textbf{(records)}
    & \textbf{AUROC}
    & \textbf{AUPR} \\
    \midrule
    Glial
    & 41
    & $0.743 \pm 0.030$
    & $0.716 \pm 0.047$ \\

    Neuronal / neuroblastic / glioneuronal
    & 19
    & $0.687 \pm 0.044$
    & $0.464 \pm 0.027$ \\

    Epithelial / neuroepithelial interface
    & 8
    & $0.804 \pm 0.044$
    & $0.428 \pm 0.115$ \\

    Meningeal / mesenchymal / mesoderm
    & 6
    & $0.627 \pm 0.121$
    & $0.199 \pm 0.081$ \\

    Neural crest / Peripheral nerve
    & 6
    & $0.817 \pm 0.085$
    & $0.287 \pm 0.104$ \\
    \bottomrule
  \end{tabular}
\end{table}

\begin{table}
  \centering
  \caption{
   {Macro-AUROC across five pretrained WSI tile encoders. Results were calculated from pooled out-of-fold predictions and reported as mean \(\pm\) standard deviation across five seeds. Bold indicates the highest displayed mean in each row.}
  }
  \label{tab:ablation_encoder}
  \begin{adjustbox}{max width=\textwidth}
  \begin{tabular}{lccccc}
    \toprule
    \textbf{Training configuration}
    & \textbf{Prov-GigaPath}~\cite{xu2024whole}
    & \textbf{Hibou-v2}~\cite{nechaev_hibou_2024}
    & \textbf{mSTAR}~\cite{xu2025multimodal}
    & \textbf{PLIP}~\cite{huang2023visual}
    & \textbf{Virchow2}~\cite{zimmermann_virchow2_2024} \\
    \midrule
    WSI-only
    & $0.604 \pm 0.045$
    & $0.569 \pm 0.052$
    & $0.649 \pm 0.054$
    & $0.596 \pm 0.033$
    & $\mathbf{0.702 \pm 0.021}$ \\

    Patient-contrastive
    & $0.670 \pm 0.044$
    & $0.646 \pm 0.026$
    & $0.710 \pm 0.058$
    & $0.635 \pm 0.063$
    & $\mathbf{0.784 \pm 0.059}$ \\

    Lineage-contrastive
    & $0.645 \pm 0.070$
    & $0.669 \pm 0.040$
    & $0.661 \pm 0.017$
    & $0.575 \pm 0.050$
    & $\mathbf{0.704 \pm 0.057}$ \\

    Methylation-component regression
    & $0.620 \pm 0.056$
    & $0.631 \pm 0.027$
    & $0.677 \pm 0.047$
    & $0.606 \pm 0.046$
    & $\mathbf{0.736 \pm 0.021}$ \\

    Lineage-contrastive + regression
    & $0.683 \pm 0.073$
    & $0.688 \pm 0.009$
    & $0.683 \pm 0.039$
    & $0.581 \pm 0.051$
    & $\mathbf{0.719 \pm 0.022}$ \\
    \bottomrule
  \end{tabular}
  \end{adjustbox}
\end{table}

\begin{table}
  \centering
  \caption{
   {Macro-AUROC across methylation-component counts under Virchow2. Results were calculated from pooled out-of-fold predictions and reported as mean \(\pm\) standard deviation across five seeds. Bold indicates the highest displayed mean in each row. WSI-only is omitted because it does not use methylation components.}
  }
  \label{tab:supervision_npcs}
  \begin{adjustbox}{max width=\textwidth}
  \begin{tabular}{lcccc}
    \toprule
    \textbf{Training configuration}
    & \(\boldsymbol{K=4}\)
    & \(\boldsymbol{K=8}\)
    & \(\boldsymbol{K=16}\)
    & \(\boldsymbol{K=32}\) \\
    \midrule
    Patient-contrastive
    & $0.774 \pm 0.020$
    & $\mathbf{0.784 \pm 0.059}$
    & $0.751 \pm 0.060$
    & $0.700 \pm 0.062$ \\

    Lineage-contrastive
    & $\mathbf{0.711 \pm 0.038}$
    & $0.704 \pm 0.057$
    & $0.689 \pm 0.055$
    & $0.669 \pm 0.074$ \\

    Methylation-component regression
    & $0.734 \pm 0.032$
    & $\mathbf{0.736 \pm 0.021}$
    & $0.735 \pm 0.028$
    & $0.707 \pm 0.048$ \\

    Lineage-contrastive + regression
    & $\mathbf{0.742 \pm 0.037}$
    & $0.719 \pm 0.022$
    & $0.702 \pm 0.067$
    & $0.680 \pm 0.076$ \\
    \bottomrule
  \end{tabular}
  \end{adjustbox}
\end{table}

\subsection{WSI-encoder ablation}
\label{sec:encoder_ablation}

 {
Virchow2 produced the highest observed mean macro-AUROC for all five training configurations (Table~\ref{tab:ablation_encoder}). The patient-contrastive training configuration produced higher observed means than WSI-only classification under every encoder, confirming that the presence of patient level information during training does indeed improve performance meaningfully. It should be noted that these comparisons are descriptive, because formal paired comparisons between encoders were not performed.
}

\subsection{Component-count ablation}
\label{sec:component_ablation}

Performance varied with the number of methylation components used for supervision (Table~\ref{tab:supervision_npcs}). The highest overall performance across all component counts and training configurations is the patient-contrastive configuration under $k = 8$ components. Across all component ablations, the rank order of the arms remains fairly consistent, with the patient-contrastive arm ranking highest across  {$K=4$, $K=8$, and $K=16$}, and the lineage-contrastive arm ranking lowest. We report $k=8$ throughout the main text.

\section{New or breakthrough work to be presented}
We present a controlled comparison of five training configurations for classifying a custom five-group methylation-derived tumor-lineage label from routine H\&E WSIs. Using a shared gated-attention DeepMIL backbone and identical case-grouped cross-validation, we compare WSI-only classification with patient-contrastive supervision, lineage-contrastive supervision, methylation-component regression, and combined lineage-contrastive and regression supervision. This design evaluates how different forms of training-time methylation supervision affect WSI-only inference while holding the model architecture and experimental procedure constant. We further examine sensitivity to the pretrained pathology foundation-model encoder and the number of methylation components used for supervision.

\section{Conclusion}

 {In this study, we compared five training configurations for classifying a custom five-group methylation-derived tumor-lineage label from H\&E WSIs using a shared gated-attention DeepMIL backbone and case-grouped five-fold cross-validation. Methylation measurements were used only as training-time supervision, and all configurations required only the WSI at inference. The model using patient-level contrastive loss achieved the best observed performance, reaching a macro-AUROC of \(0.784\), compared with \(0.702\) for WSI-only classification. Future studies should validate these findings using larger, more balanced, and independent cohorts.}

\section{ACKNOWLEDGMENTS}
This research was supported by the WCM Radiology AIMI Fellowship, WCM CTSC 2027 Pilot Award, NIH 1R01HL174863-01A1(Sabuncu), and 1U54DK144866-01(Sabuncu).

\newpage
\bibliographystyle{spiebib} 
\bibliography{main}

\end{document}